\documentclass[11pt]{article}
\usepackage[T1]{fontenc}
\usepackage{lmodern}
\usepackage[margin=1in]{geometry}
\usepackage{graphicx}
\usepackage{subcaption}
\usepackage{float}
\usepackage{needspace}
\usepackage{amsmath}
\usepackage{amssymb}
\usepackage{booktabs}
\usepackage{tabularx}
\usepackage{longtable}
\usepackage{url}
\usepackage[numbers,sort&compress]{natbib}
\usepackage[hidelinks]{hyperref}

\title{CSTLoc: Adapting Vision Foundation Models for Cross-SpatioTemporal Instance Localization}

\author{Chang Yao \quad Bingwei Hui\textsuperscript{*} \quad Hongqi Fan\\[4pt]
\small The National Key Laboratory of Automatic Target Recognition,\\
\small College of Electronic Science and Technology,\\
\small National University of Defense Technology, Changsha, Hunan, China\\
\small \textsuperscript{*}Corresponding author: \texttt{huibingwei07@nudt.edu.cn}}

\date{}

\begin{document}
\maketitle

\begin{abstract}
Vision foundation models provide transferable representations, but their generic similarity is not optimized for cross-modal instance identity. We study visible-to-infrared instance localization: given a visible crop from one time, the goal is to localize the same individual in an infrared full frame from another time amid same-category distractors. We construct CSTLoc (Cross-SpatioTemporal Localization), a benchmark of 117 instances with per-frame distractor annotations, difficulty grades, and seen/unseen splits, evaluated by the percentage of correct keypoints (PCK). Using frozen DINOv2 and InfMAE backbones, we decompose the task into spatial proposal generation and candidate-level identity verification. The locator already achieves a PCK-oracle@20 of 0.8513; candidate selection is the principal remaining error. We therefore introduce a Template-Contrastive Identity Adapter (TCIA), which applies role-specific LoRA to frozen DINOv2 features and learns identity discrimination from same-scene distractors and mismatched templates. On 327{,}772 test pairs, Ours reaches a pair-macro PCK@$0.5\cdot\max$ of 0.5543, 34.3 percentage points above the strongest direct-transfer baseline (Grounding DINO) and 18.7 above the supervised simple-fusion front end. On the hard subset, TCIA reduces background misses from 21.3\% to 10.0\% and cuts temporal-separation decay from 13.1 to 7.0 percentage points. These results identify candidate-level identity adaptation as key to transferring foundation models to cross-spatiotemporal instance localization. Code and the CSTLoc dataset will be publicly available at \url{https://github.com/ChangExplorer/CSTLoc}.
\end{abstract}

\section{INTRODUCTION}

Vision foundation models have become a general source of transferable visual representations \cite{dinov2,imagebind}, including modality-specific pretraining for infrared imagery \cite{infmae}. Cross-modal instance localization poses a distinct adaptation problem: the correct target and its distractors can share category semantics while differing in individual identity, and their visible and infrared appearances need not be aligned by generic feature similarity. Efficiently adapting frozen representations to this identity-level decision is therefore central to their use beyond conventional image classification and text-guided recognition.

A representative setting arises in aerial search and monitoring. Thermal infrared imaging supports operation at night and under low visibility, whereas visible imaging provides texture and color details. A vehicle marked in a daytime visible image may need to be found in a nighttime infrared full frame, or a target observed at one time may need to be localized again at another. Existing visible--infrared (VIS--IR) paradigms make different assumptions: fusion detection usually requires paired inputs from the same frame and field of view \cite{tardal,cmx,uavbench,drone_vd}, tracking depends on inter-frame continuity \cite{dutvtuav,dimp,transt,ostrack}, and re-identification typically ranks candidates in a pre-cropped gallery \cite{caj,agvpreid,ogreid}.

\begin{figure}[H]
\centering
\begin{subfigure}{0.49\textwidth}
\centering
\includegraphics[width=\linewidth]{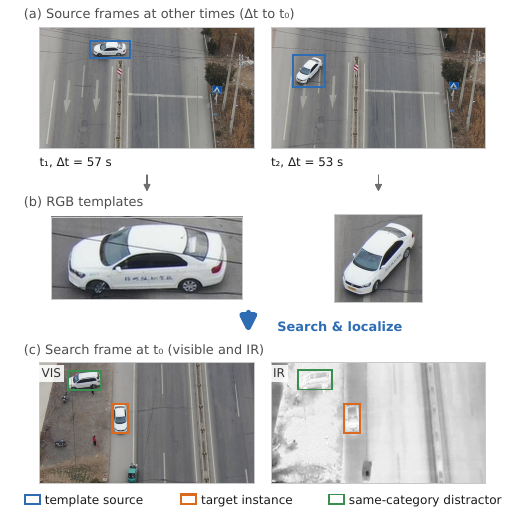}
\caption{Task illustration}
\label{fig:task}
\end{subfigure}\hfill
\begin{subfigure}{0.49\textwidth}
\centering
\includegraphics[width=\linewidth]{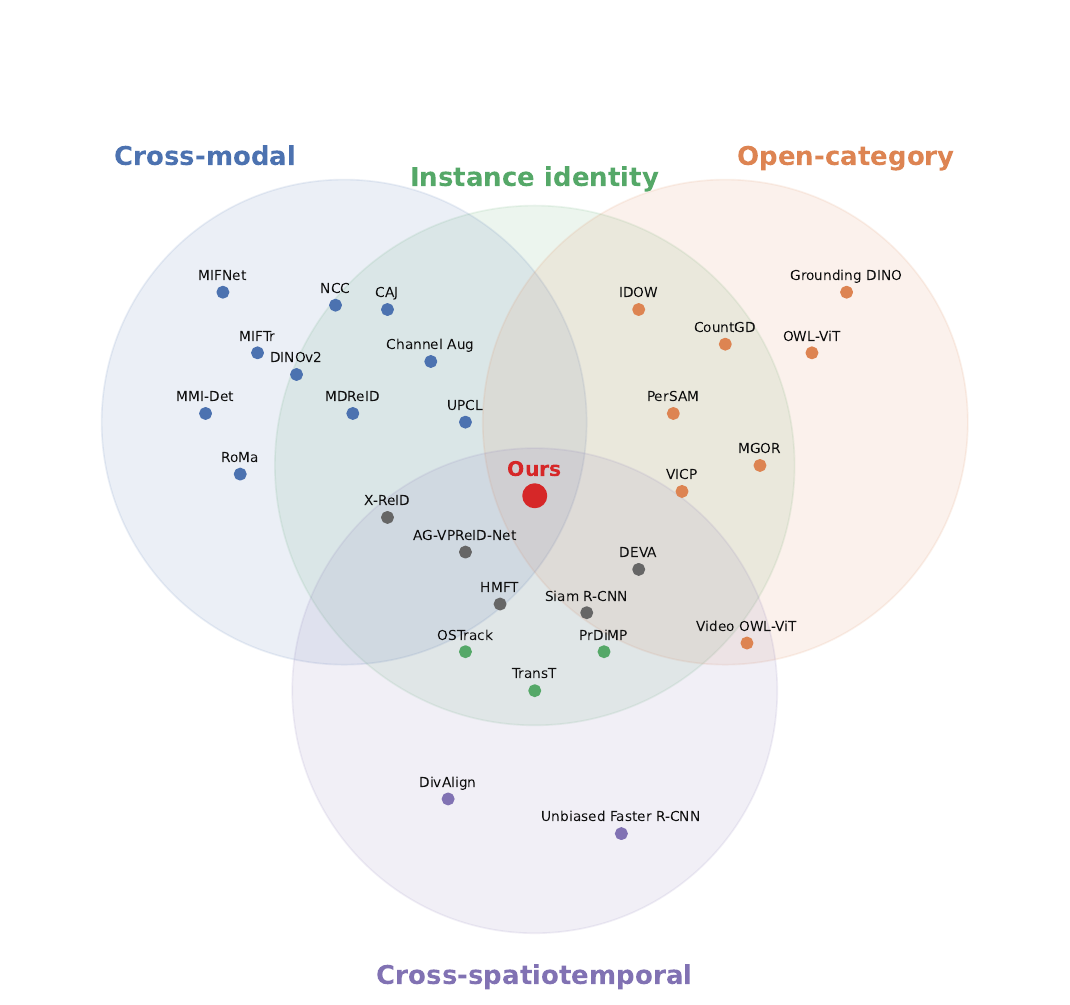}
\caption{Capability coverage}
\label{fig:matrix}
\end{subfigure}
\caption{Task and capability coverage. (a) Given visible templates acquired at other times, the goal is to localize the same instance in an infrared search frame at $t_0$ despite same-category distractors. (b) Related paradigms are compared by cross-modal input, open-category operation, instance-level discrimination, and cross-spatiotemporal separation. Each point denotes a capability combination rather than performance. Instance identity refers to discrimination among individual objects rather than category-level instance detection.}
\end{figure}

We instead consider an asynchronous visible template and an uncropped infrared search scene containing same-category distractors (Figure~\ref{fig:task}). This setting combines cross-modal input, cross-spatiotemporal separation, instance-level discrimination, and category-free identity verification. Category-free means that neither training nor inference requires a category vocabulary or a closed classification head.

Existing paradigms cover subsets of these properties. Tracking assumes temporal continuity. Person search already unifies detection and identification in uncropped scenes and has been extended to visible--infrared pedestrian search \cite{g2aps,mmps}. Our task instead addresses multicategory instances, asynchronous localization from a visible template acquired at another time to an infrared full frame, and explicit separation of spatial localization from identity selection through same-category distractor annotations. Exemplar-guided localization generally uses same-modality exemplars and scenes \cite{agricount,sylph,insdet_ow}. Cross-modal image matching produces geometric correspondences but does not directly make instance-level decisions \cite{roma,marco,minima}. To our knowledge, no public benchmark jointly requires a single visible template, a complete infrared scene, same-frame same-category distractors, category-free operation, and instance-level point output (Figure~\ref{fig:matrix}).

Our central insight is that frozen foundation-model features can provide high-recall spatial evidence before they provide reliable cross-modal identity decisions. Lightweight correlation modulation places the target among the top-20 candidates in most cases, whereas appearance variation across modalities makes discrimination among same-category candidates the principal remaining error. We therefore target adaptation at candidate-level identity verification rather than retraining either backbone, and make four contributions:

\begin{enumerate}
  \item \textbf{CSTLoc benchmark and evaluation protocol}: a cross-spatiotemporal VIS$\to$IR instance localization dataset derived from the long-term subset of DUT-VTUAV \cite{dutvtuav}, with per-frame same-category distractor annotations, difficulty grades, and seen/unseen splits. Pair-macro, trial-micro, and instance-macro aggregation provide template-level, full-trial, and instance-balanced views (Sections 2.1 and 2.2).
  \item \textbf{Bottleneck analysis of proposal recall and identity selection}: candidate ceilings separate spatial proposal recall from identity selection, while instance rank-1, temporal separation, and failure modes characterize the structure of the remaining error in the localization system (Section 3.3).
  \item \textbf{Identity-focused parameter-efficient adaptation}: a correlation locator with two frozen backbones generates proposals, and TCIA learns candidate-level identity verification through role-specific low-rank adaptation (LoRA), same-scene hard negatives, and mismatched-template contrast without a category vocabulary (Section 2.3).
  \item \textbf{Instance-level evidence and component analysis}: three-seed results, instance-cluster bootstrap intervals, and component ablations quantify the gains from identity adaptation; CorrLayer contributes an improvement at the locator stage (simple fusion 0.3676 to CorrLayer 0.4131), and the random feature regularizer further improves unseen performance (Sections 3.1 and 3.2).
\end{enumerate}

\subsection*{Related Work}

We organize related research around foundation-model transfer and the input assumptions and discrimination objectives that shape asynchronous template-to-scene search.

\paragraph{Foundation models and modality transfer} Self-supervised backbones provide frozen features for many downstream tasks \cite{dinov2,imagebind}. InfMAE introduced masked autoencoder pretraining to the infrared modality with public weights \cite{infmae}. DuGI-MAE improves infrared masked autoencoding through dual-domain guidance \cite{dugimae}. Global and local guidance from visible foundation models can also enhance infrared representations \cite{infmae_enh}. Frozen backbones with lightweight adapters offer a parameter-efficient route to cross-modal transfer \cite{realm}. Controllable thermal synthesis \cite{text2thermal} and privileged distillation \cite{patt} provide complementary data and supervision strategies. These studies motivate retaining pretrained representations while adapting the decision required by the target task.

\paragraph{Visible--infrared fusion perception and detection} Fusion detection follows three main directions. For feature interaction and frequency-domain modulation, TarDAL introduced target-aware dual adversarial learning and a multi-scenario benchmark \cite{tardal}. CMX generalized cross-modal fusion to RGB-X inputs \cite{cmx}. FoCal separated shared structures from modality-specific components in the frequency domain \cite{focal}, while MMI-det compared multimodal integration strategies \cite{mmidet}. For registration-free and reliability-aware modeling, S2A processes local misalignment from semantics to space \cite{s2a}. RA-SOD explicitly estimates modality reliability \cite{rasod}, and ACT reduces paired-annotation requirements through cycle consistency and consensus pseudo-labels \cite{act}. Other studies examine category-specific fusion gains and the role of target-level cross-modal correspondence \cite{m3t,camo}. These works advance synchronous bimodal perception but generally assume paired fields of view. Their feature interactions can inform template--scene models but do not replace asynchronous instance search.

\paragraph{Cross-modal matching and dense correspondence} Deep learning has reshaped the classical matching pipeline \cite{matching_survey}. Normalized cross-correlation (NCC) provides a training-free baseline for measuring the net gain from learned matching. Cross-modal matching must handle nonlinear radiometric differences and geometric deformation jointly. RRSI constructs radiation-, rotation-, and scale-invariant descriptors \cite{rrsi}. MINIMA and XoFTR unify multimodal matching through modality-invariant features \cite{minima,xoftr}, while systematic evaluation shows that single-modality matchers degrade under cross-modal inputs \cite{cmbench}. In semantic correspondence, RoMa established a dense matching baseline \cite{roma}. MARCO explored unseen-category generalization through self-distilled dense supervision \cite{marco}, and ImCorr analyzed the quantization limits of grid readout \cite{imcorr}. These methods validate local geometric correspondence but do not directly determine which same-category instance shares the template identity.

\paragraph{Re-identification and person search} Classical cross-modal ReID methods include channel-augmented joint learning \cite{caj}, weakly supervised identity association \cite{wslvireid}, and view-aware alignment \cite{visa}. The AG-VPReID aerial--ground benchmark exposes the combined effects of viewpoint and modality differences \cite{agvpreid,agvpreidvir}. MDReID studies modality disentanglement \cite{mdreid}, and OG-ReID studies category generalization \cite{ogreid}. Both inform identity modeling, but their evaluation remains centered on gallery ranking. Person search unifies detection and identification in uncropped scenes. G2APS introduced ground-to-aerial cross-platform person search \cite{g2aps}, and MMPS extended person search to visible--infrared inputs \cite{mmps}. These works establish query-guided instance search in complete scenes. CSTLoc extends this direction to multicategory targets through asynchronous visible-template--infrared-scene pairs without intermediate frames, per-frame same-category distractor annotations, and a point-prediction protocol for cross-spatiotemporal instance localization.

\paragraph{Exemplar-guided and open-category localization} AgriCountDINO conditions frozen multiscale features on exemplar boxes for category-agnostic counting and localization \cite{agricount}. Sylph generates conditional parameters for few-shot detectors with a hypernetwork \cite{sylph}. PerSAM performs personalized segmentation from one reference image and mask \cite{persam}, while CountGD combines exemplars and text for open-world counting \cite{countgd}. CLIP provides zero-shot semantic discrimination \cite{clip}. Open-instance detection and open-vocabulary detection further extend the range of target categories \cite{insdet_ow,nids_adapt,glip,groundingdino,ovd_survey}. This line of research primarily addresses single-modality or text--image settings. Pairing visible exemplars with infrared scenes superimposes modality shifts on instance appearance differences. Category openness therefore does not automatically yield cross-modal instance discrimination.

\paragraph{Cross-view localization and tracking} Cross-view geo-localization relies largely on prompt conditioning and retrieval--matching cooperation. MoPT encodes multimodal prompts as token sequences \cite{mopuav}. GeoBridge++ bridges multi-view retrieval with geographic knowledge \cite{geobridge}, and RIM integrates retrieval with matching \cite{rim}. These tasks localize scene-level geographic entities, with differences arising mainly from viewpoint rather than spectrum. Single-object tracking shares our cropped-query input form. Methods range from discriminative model prediction \cite{dimp} to Transformer attention interactions \cite{transt,ostrack} and aerial visible--infrared tracking \cite{dutvtuav}, but all use temporal context to varying degrees. Our task provides no intermediate frames, and templates and scenes are separated by at least 30 frames. Continuous motion priors from trackers therefore cannot be applied directly.

In summary, frozen foundation models supply transferable features but do not by themselves define an asynchronous cross-modal identity decision. Tracking requires intermediate frames, ReID typically ranks cropped galleries, and person search focuses on pedestrians. Exemplar-guided localization and open-vocabulary detection do not directly address identity shifts from visible templates to infrared scenes, while cross-modal matching lacks instance-level decisions. We therefore focus on efficient identity adaptation in complete infrared scenes.

\section{MATERIALS AND METHODS}

We first formalize the task and describe the construction and splits of CSTLoc. We then define the evaluation protocol and present the two-stage method comprising proposal generation and identity verification.

\subsection{Task Formulation and CSTLoc Benchmark Construction}

\paragraph{Task formulation} Given one or more visible crops (templates) $\{T_i\}_{i=1}^{N}$ of a target instance and an infrared scene $I$, the model outputs the target location $\hat{p}=(\hat{x},\hat{y})$ in $I$. The scene and templates are acquired at different times, with no intermediate frames available. The scene may contain multiple distractor instances from the same category as the target.

\paragraph{Data source and cross-spatiotemporal sampling} The benchmark is derived from the long-term (LT) subset of DUT-VTUAV \cite{dutvtuav}. DUT-VTUAV provides registered visible--infrared videos from aerial viewpoints. CSTLoc selects 117 instances across eight categories. Each source sequence corresponds to one target instance and is stored in one instance directory. The source sequences span approximately 5.83 hours, with individual durations from 16.4 to 907.1 seconds. Our cross-spatiotemporal setting samples non-contiguous frames within each source sequence to support instance localization across different temporal separations.

Templates are sampled at frames 0, 60, 120, and so on, while search frames are sampled at frames 30, 90, 150, and so on. The two sets share no frames. Both RGB and IR modalities are retained at each sampling time, producing 7{,}407 template image pairs and 9{,}933 scene image pairs. The benchmark therefore supports the primary VIS$\to$IR task and retains data interfaces for IR$\to$IR and IR$\to$VIS. Templates undergo sequence-attribute prescreening and manual review to remove frames with severe occlusion or insufficient target visibility.

\paragraph{Same-category distractor annotation} Each frame contains one target box and boxes for same-category distractor instances. Distractors are annotated through automatic pre-annotation, geometric transfer between modalities, and manual review. These annotations separately measure localization to a distractor and identification of the correct instance. They also support difficulty grading and failure diagnosis.

\begin{figure}[H]
\centering
\includegraphics[width=\textwidth]{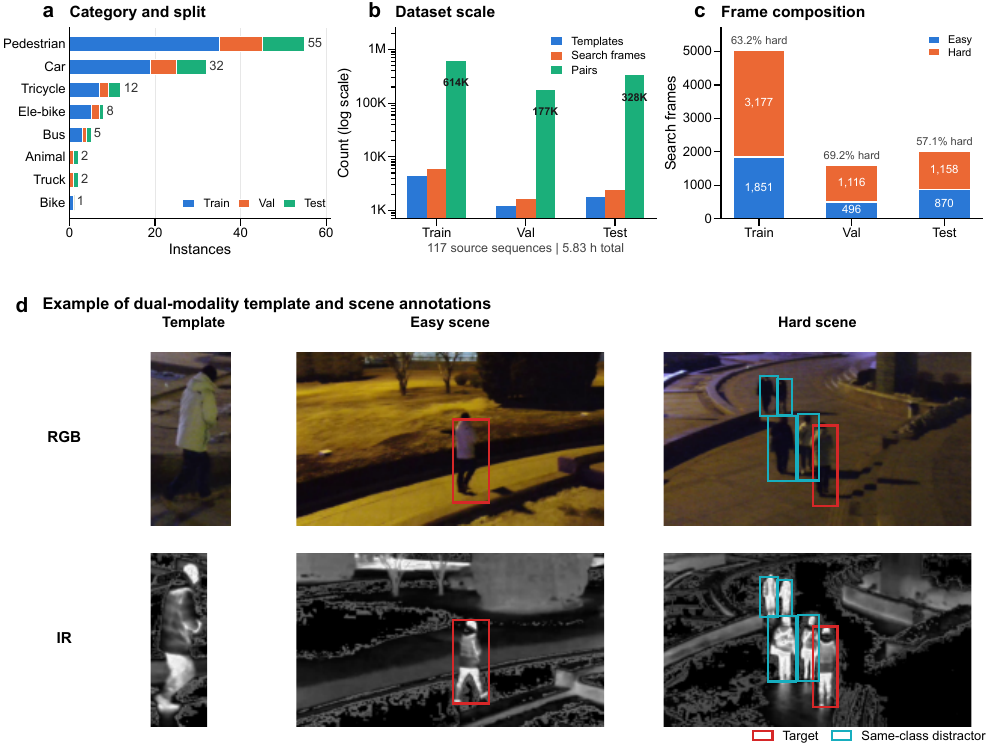}
\caption{CSTLoc overview. (a) Categories and instance-level splits. (b) Numbers of templates, search frames, and pairs on a logarithmic scale, covering 117 source sequences and approximately 5.83 hours. (c) Easy/hard composition of search frames. (d) Dual-modality templates and easy/hard scenes of the same instance, with target boxes in red and same-category distractors in cyan. Pair bars in (b) use all 117 source directories before exclusions, including 177{,}404 val pairs. Excluding six instances with unusable visible templates leaves 1{,}113{,}580 valid pairs, including 171{,}587 val pairs.}
\label{fig:dataset_overview}
\end{figure}

\paragraph{Splits and valid pairs} The 117 instance directories are divided into train/val/test splits of 70/23/24. Animal and truck are excluded from training and used for unseen-category evaluation. The benchmark contains 7{,}407 templates, 9{,}933 scene images, and 1{,}119{,}397 pairs before exclusions. Six instances have no usable visible templates. The valid directory counts for this task are therefore 67/20/24, with 614{,}221/171{,}587/327{,}772 valid pairs, respectively. Supplementary Table S1 lists the exclusions. Figure~\ref{fig:dataset_overview} summarizes the categories, scale, and difficulty composition.

\subsection{Evaluation Protocol}

The atomic evaluation unit is a test pair comprising an instance, a template, and a scene frame; one model evaluation of this unit is called a trial. A prediction is correct when
\begin{equation}
\|\hat{p}-p^{*}\|_2 < \tau \cdot \max\{h^{*}, w^{*}\},\quad \tau=0.5,
\label{eq:pck}
\end{equation}
where $(p^{*}, h^{*}, w^{*})$ are the center, height, and width of the annotated instance box. This criterion follows the center-based convention in tracking \cite{dutvtuav}. The primary metric is the percentage of correct keypoints, PCK@$0.5\cdot\max$, defined by Equation~\eqref{eq:pck}. Scaling tolerance by the long side avoids an overly strict absolute error limit from the short side of elongated objects. PCK@$0.5\cdot\min$ and box-based instance rank-1 provide stricter complementary readings. Together with these two metrics, threshold-swept area under the curve (AUC), easy/hard stratification, normalized temporal curves, failure modes, seen/unseen groups, and per-frame latency provide complementary diagnostic views. AUC is the arithmetic mean of pair-macro PCK at ten thresholds, $\tau=0.1,0.2,\ldots,1.0$. Scenes with at least one same-category distractor are hard; all others are easy.

\paragraph{Aggregation} The 24 test instances have between 6 and 280 template pairs each. Averaging all trials directly would assign greater weight to instances with more template pairs. Let $\mathcal{I}$ denote the instance set, $\mathcal{P}$ the set of template pairs $(i,m)$, $\mathcal{P}_i$ the subset for instance $i$, $n_{im}$ the number of trials for template pair $(i,m)$, and $h_{ims}\in\{0,1\}$ the hit indicator for trial $s$. Pair-macro, trial-micro, and instance-macro aggregation are defined as
\begin{align}
\mathrm{PCK}_{\text{pair-macro}} &= \frac{1}{|\mathcal{P}|}\sum_{(i,m)\in\mathcal{P}}\frac{1}{n_{im}}\sum_{s=1}^{n_{im}} h_{ims}, \label{eq:pair-macro}\\
\mathrm{PCK}_{\text{trial-micro}} &= \frac{1}{\sum_{(i,m)\in\mathcal{P}} n_{im}}\sum_{(i,m)\in\mathcal{P}}\sum_{s=1}^{n_{im}} h_{ims}, \label{eq:trial-micro}\\
\mathrm{PCK}_{\text{inst-macro}} &= \frac{1}{|\mathcal{I}|}\sum_{i\in\mathcal{I}}\frac{1}{|\mathcal{P}_i|}\sum_{(i,m)\in\mathcal{P}_i}\frac{1}{n_{im}}\sum_{s=1}^{n_{im}} h_{ims}. \label{eq:instance-macro}
\end{align}
Equation~\eqref{eq:pair-macro} first averages scene-frame hits within each template pair and then weights template pairs equally, corresponding to one query per template. Equation~\eqref{eq:trial-micro} weights all trials equally, whereas Equation~\eqref{eq:instance-macro} first aggregates within each instance and then weights instances equally. These views respectively characterize template queries, all predictions, and instance coverage. We report pair-macro as the primary result, trial-micro in parentheses, and instance-macro in Table~\ref{tab:instance}. This distinction follows macro/micro averaging conventions in information retrieval and classification \cite{manning2008ir,sokolova2009systematic}.

\paragraph{Instance rank-1 and failure modes} Instance rank-1 is defined on the hard subset. It equals one when the predicted point lies inside the target instance box. It equals zero when the point lies inside a same-category distractor box or outside every instance box. This metric measures whether the correct individual is selected without requiring proximity to the box center, complementing PCK. Failure decomposition first applies the PCK criterion in Equation~\eqref{eq:pck}. Only missed trials are then divided into instance confusion inside a same-category distractor box and background/miss outcomes for all remaining failures, making the three outcome classes mutually exclusive.

\subsection{Two-Stage Localization and Template-Contrastive Identity Adaptation}

\begin{figure}[H]
\centering
\includegraphics[width=\textwidth]{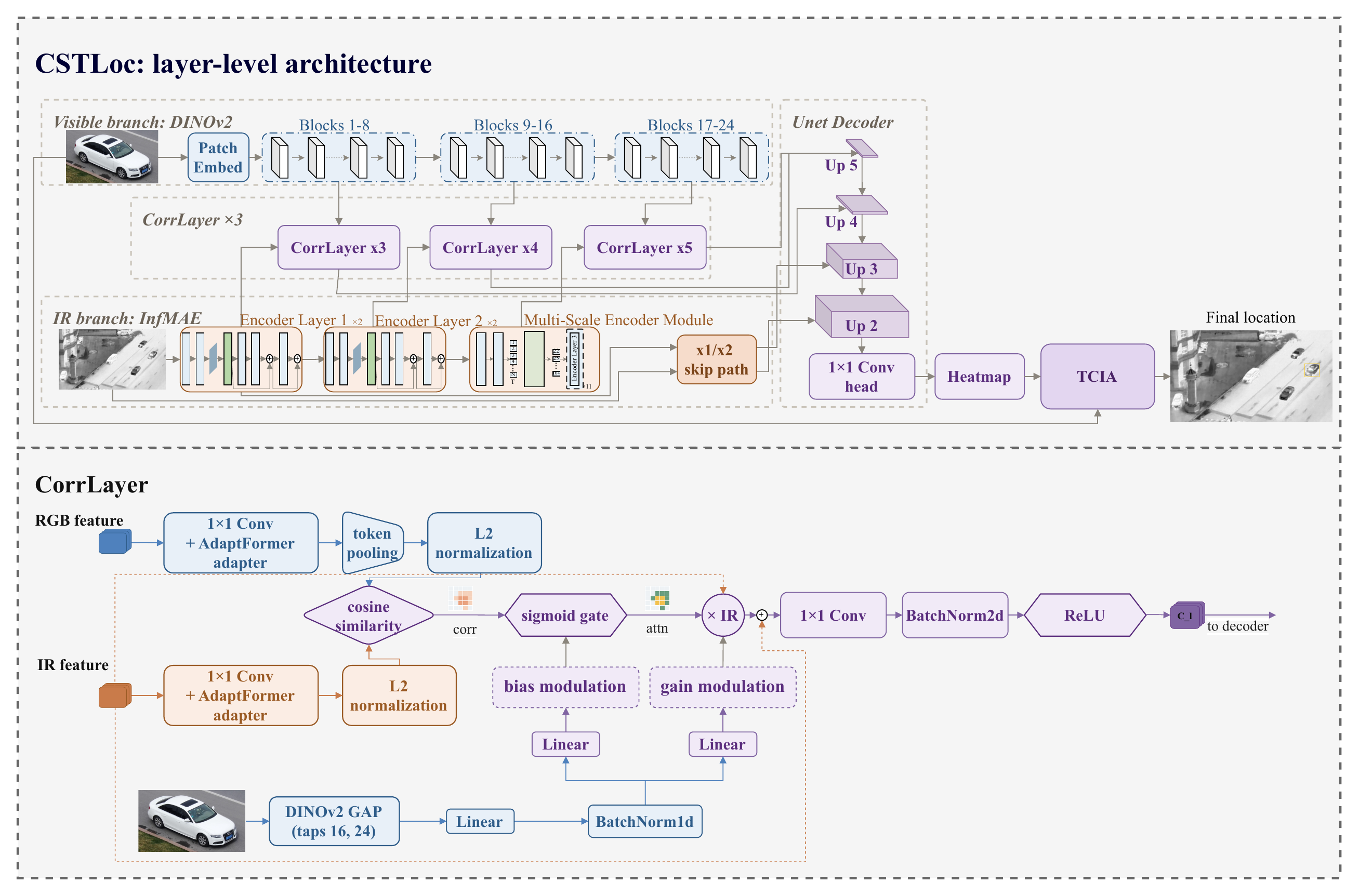}
\caption{Method architecture: the correlation locator with two frozen backbones (top) and CorrLayer (bottom). The DINOv2 template branch and InfMAE infrared branch interact through three-scale CorrLayer modulation. UNet produces a heatmap, and its top-20 peaks are passed to TCIA.}
\label{fig:arch}
\end{figure}

Our method integrates a correlation locator with two frozen backbones and a Template-Contrastive Identity Adapter (Figure~\ref{fig:arch}). The former generates high-recall proposals in the infrared full frame, while the latter verifies template identity among candidates. This division directly addresses the decoupled bottleneck between spatial recall and identity discrimination.

\paragraph{Correlation locator with two frozen backbones} Frozen DINOv2 ViT-L extracts three intermediate feature maps from the visible template \cite{dinov2}. Frozen InfMAE ViT-B extracts three-stage pyramidal features from the infrared scene \cite{infmae}, and trainable projections align their channels. These projections use AdaptFormer-style zero-initialized bottleneck adapters following the design in MARCO \cite{marco}. The two branches interact at three scales through correlation modulation layers (CorrLayer). At each location, CorrLayer computes cosine correlation maps between template and scene features. Attention and residual fusion then write the modulated information back into the scene features, and a UNet decoder produces a center-point probability heatmap. With both backbones frozen, the locator trains only 6.44M parameters, or 1.6\% of its total. TCIA adds 3.02M parameters, giving approximately 9.46M trainable parameters overall. Non-maximum suppression selects the top-20 heatmap peaks.

The template-side CorrLayer pathway also contains an input-conditioned random feature regularizer: global-average-pooled DINOv2 features are passed through a randomly initialized projection head that remains frozen. With only 67 valid training instances, this identity-free pathway is anchored to generic frozen features and restrains the trainable global modulation branch from overfitting to training-instance appearance. The frozen random orthogonal projection preserves cosine structure in expectation (JL lemma), providing an input-dependent regularizer distinct from dropout or weight decay.

The locator is supervised by a Gaussian heatmap centered on the target. An anisotropic Gaussian is generated for the target box with $\sigma_x=0.3\times$ half-width and $\sigma_y=0.3\times$ half-height, each with a lower bound of one pixel. Same-category distractor boxes produce suppression masks of the same form, and multiple boxes are combined by pointwise maxima. Let $p=\sigma(\hat{y})$ be the predicted probability, $y$ the Gaussian target, and $m$ the distractor suppression mask. The main loss is
\begin{equation}
L_{\mathrm{loc}}=
\mathbb{E}\big[(1+|p-y|)^2(1+9y)(p-y)^2\big]
+5\,\frac{\sum_i m_i p_i^2}{\max(1,\sum_i m_i)}
+L_{\mathrm{margin}}+0.1L_{\mathrm{neg}},
\label{eq:loc_loss}
\end{equation}
where the first two terms are foreground-weighted focal MSE and distractor suppression. For $L_{\mathrm{margin}}$, the same infrared scene is paired with the correct template and a same-category donor template. The correct-template logit at the GT location must exceed the donor template's maximum whole-image logit by at least 2.0. $L_{\mathrm{neg}}$ further suppresses the donor response. This objective constrains the locator to use template identity rather than infrared saliency alone. During training, Gaussian-readout cross-entropy and L2 self-distillation are also applied to the x4 correlation map with weights of 0.1 and 0.05, respectively. They constrain the adapted correlation map to remain close to the frozen base.

\begin{figure}[H]
\centering
\includegraphics[width=\textwidth]{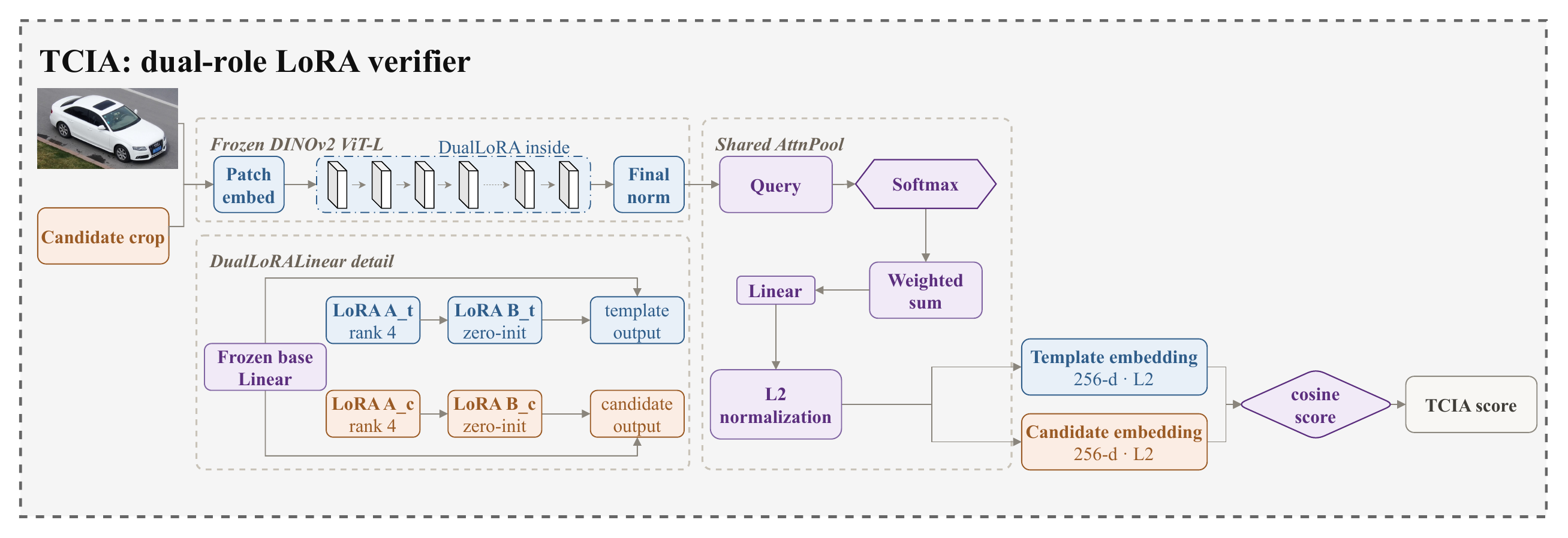}
\caption{TCIA architecture. Templates and candidates share frozen DINOv2 ViT-L. Dual-role LoRA and shared AttnPool produce 256-dimensional identity embeddings, whose cosine similarity provides the candidate score.}
\label{fig:tcia}
\end{figure}

\paragraph{Template-Contrastive Identity Adapter (TCIA)} TCIA converts template identity from a one-off generic similarity at inference into an optimizable candidate-discrimination signal during training (Figure~\ref{fig:tcia}). Frozen DINOv2 ViT-L encodes the template and each $224\times224$ candidate crop separately. Each role has its own LoRA with rank 4, applied to qkv/fc1/fc2 in all 24 blocks. A shared 256-dimensional attention-pooling head produces L2-normalized identity embeddings, and cosine similarity gives the candidate score. Neither training nor inference requires target categories.

TCIA training uses top-20 peak candidates generated by the locator on the training split. Each trial contains GT-positive peaks, same-scene same-category distractor peaks, and other negative peaks. Episodic sampling organizes batches as two instances by two trials, exposing same-scene hard negatives and mismatched templates within each batch. Multi-positive InfoNCE (Equation~\eqref{eq:info}) normalizes the true-template score $s^{\mathrm{r}}_c$ over all candidates $C$, with only positive candidates $P$ in the numerator:
\begin{equation}
L_{\mathrm{info}}=-\log\frac{\sum_{c\in P}\exp(s^{\mathrm{r}}_c/\tau)}{\sum_{c\in C}\exp(s^{\mathrm{r}}_c/\tau)},
\label{eq:info}
\end{equation}
where $\tau=0.07$ is the temperature. A mismatched-template margin requires the true-template similarity at the first positive peak $c_0$ to exceed the mismatched-template similarity by at least 0.2:
\begin{equation}
L_{\mathrm{wrong}}=\max\!\left(0,\,0.2-s^{\mathrm{r}}_{c_0}+s^{\mathrm{w}}_{c_0}\right),
\label{eq:wrong}
\end{equation}
where $s^{\mathrm{w}}$ is the similarity between the same candidate and a template from another instance of the same category. The total loss is defined by Equation~\eqref{eq:tcia_loss}:
\begin{equation}
L=L_{\mathrm{info}}+0.5L_{\mathrm{wrong}}.
\label{eq:tcia_loss}
\end{equation}
The 0.2 margin in Equation~\eqref{eq:wrong} is a cosine-similarity difference. Each TCIA training trial contains at least one positive peak, and collation deterministically places the first positive peak at index 0. At inference, TCIA scores the top-20 candidates and selects the argmax. If no candidate is positive, it still returns the highest-scoring location from the available candidates without a special branch. TCIA generates no candidates, and no additional reranking stage is applied after its candidate scoring.

\subsection{Experimental Design}

Our locator and TCIA were trained on a single RTX 4090 with 24 GB of memory. The locator used a batch size of 12, an initial learning rate of $5\times10^{-5}$, at most 100 epochs, and an early-stopping patience of 6. TCIA was trained on training-split top-20 candidates generated by the frozen locator. It used at most 15 epochs, evaluation every 2 epochs, and an early-stopping patience of 3. Locator checkpoints were selected by overall trial-micro PCK@$0.5\cdot\max$ on val. TCIA checkpoints were selected by pair-macro on val. Trial-micro selection for the locator weights all validation trials equally, whereas pair-macro selection for TCIA aligns template-level candidate selection with the primary metric. We used AdamW with learning rates of $10^{-3}$ for attention-head parameters and $10^{-4}$ for LoRA parameters, together with bf16 mixed precision.

The five external baselines were directly transferred without updating their parameters on our training split. We unified their different output forms into point predictions as follows. NCC scanned the infrared frame with grayscale templates at scales of 0.75, 1.0, and 1.5 and selected the maximum response across scales. PerSAM used the central 80\% of the template as its reference mask and returned the centroid of the final mask; an empty mask counted as a miss. RoMa used the confidence-weighted centroid of its 200 most confident matches. DINOv2 computed cosine similarities between the mean template-token descriptor and dense infrared patch features, then selected the center of the highest-scoring patch. Grounding DINO used the instance category name as its text prompt and returned the center of the highest-scoring detection box without using the visible template. These baselines measure how existing paradigms localize instances when directly transferred to this task. Existing multimodal large language models align heterogeneous inputs in the language space and do not provide pixel-level localization of fine-grained instance identity across modalities; we therefore do not include this paradigm as a baseline.

\section{RESULTS AND DISCUSSION}

The results first compare five direct-transfer paradigms and characterize performance through instance-balanced and per-instance results. Component ablations, candidate ceilings, temporal separation, and failure structures then identify the sources of improvement and the remaining task bottleneck.

\subsection{Comparison with Representative Paradigms}

Table~\ref{tab:main} summarizes final localization on all 327{,}772 CSTLoc test pairs. Latency was measured frame by frame on one RTX 4090 with batch size 1: one template was selected for each instance, and latency was averaged over all scene frames of that instance. It includes image loading, preprocessing, model forward passes, and prediction post-processing. NCC is a CPU method.

\begin{table}[t]
\caption{Main results. Ours (the complete method) reports three-seed means, with a per-seed standard deviation of 0.0015 for overall PCK. Parentheses contain trial-micro overall PCK; other metrics use pair-macro aggregation.}
\centering\scriptsize\setlength{\tabcolsep}{1.2pt}
\begin{tabularx}{\linewidth}{@{}Xcccccccc@{}}
\toprule
System & Overall & Easy & Hard & Seen & Unseen & PCK@min & AUC & Latency/ms \\
\midrule
Exemplar-conditioned segmentation (PerSAM \cite{persam}) & 0.0440 (0.0510) & 0.0640 & 0.0354 & 0.0414 & 0.0639 & 0.0206 & 0.0540 & 339.0 \\
Classical template matching (NCC) & 0.0633 (0.0866) & 0.0970 & 0.0437 & 0.0580 & 0.1045 & 0.0266 & 0.0634 & 76.2 \\
Cross-modal dense matching (RoMa \cite{roma}) & 0.1745 (0.1798) & 0.2558 & 0.1377 & 0.1768 & 0.1563 & 0.1146 & 0.1730 & 749.3 \\
Frozen feature retrieval (DINOv2 \cite{dinov2}+sliding window) & 0.2071 (0.2302) & 0.3190 & 0.1783 & 0.2015 & 0.2504 & 0.1053 & 0.1970 & \textbf{58.9} \\
Open-vocabulary detection (Grounding DINO \cite{groundingdino}) & 0.2116 (0.2690) & 0.3053 & 0.1902 & 0.2277 & 0.0876 & 0.1740 & 0.2225 & 114.5 \\
\midrule
\textbf{Ours} & \textbf{0.5543 (0.6917)} & \textbf{0.7971} & \textbf{0.4773} & \textbf{0.5662} & \textbf{0.4618} & \textbf{0.4483} & \textbf{0.5001} & 120.8 \\
\bottomrule
\end{tabularx}
\label{tab:main}
\end{table}

Ours achieves an overall pair-macro PCK of 0.5543, improving on the strongest direct-transfer baseline, Grounding DINO at 0.2116, by 34.3 percentage points. Relative to the supervised simple-fusion front end (0.3676, Table~\ref{tab:ablation}), the gain is +18.7 percentage points. Relative to Grounding DINO, hard-subset PCK increases from 0.1902 to 0.4773. The baseline failure structures align with their input assumptions. PerSAM produces empty masks and region segmentation errors, while NCC struggles to form correct peaks from cross-modal grayscale correlation. RoMa and Grounding DINO provide approximate regions but lack identity discrimination among same-category individuals. DINOv2 sliding-window retrieval obtains 0.2504 on the two unseen categories, compared with 0.0876 for Grounding DINO. Visual instance features therefore transfer better than text-grounded semantics on this held-out split. At the instance level, Ours obtains three-seed means of 0.2611 on animal\_003 and 0.6941 on truck\_001, compared with 0.0998 and 0.4802 for Ours-Locator-only. These values reveal distinct localization difficulty in the two held-out instances. Because the unseen evaluation currently rests on two held-out instances, these readings characterize instance-level difficulty rather than providing a statistically powered estimate of unseen-category generalization; Section 3.4 discusses broadening the held-out categories.

Table~\ref{tab:instance} reports instance-balanced results and instance-resampled intervals. Ours reaches an instance-macro PCK of 0.4520, compared with 0.3793 for Ours-Locator-only. The pair-macro improvement of Ours over Ours-Locator-only is +0.1044, with a 95\% confidence interval of $[0.0420,0.1596]$. Identity adaptation therefore improves both instance-balanced and template-balanced aggregation.

\begin{table}[t]
\caption{Instance-balanced PCK and instance-cluster bootstrap intervals. The second column reports instance-macro PCK. The third column reports pair-macro differences between the complete method and each comparator with 95\% confidence intervals, using 2{,}000 resamples of the 24 test instances.}
\centering\footnotesize\setlength{\tabcolsep}{4pt}
\begin{tabularx}{\linewidth}{@{}Xcc@{}}
\toprule
System & Instance-macro & Ours$-$comparator pair-macro [95\% CI] \\
\midrule
PerSAM \cite{persam} & 0.0308 & +0.5102 [0.3601, 0.6273] \\
NCC & 0.0367 & +0.4909 [0.3487, 0.6014] \\
RoMa \cite{roma} & 0.1361 & +0.3798 [0.2305, 0.5281] \\
DINOv2 \cite{dinov2} & 0.1441 & +0.3472 [0.2047, 0.5117] \\
Grounding DINO \cite{groundingdino} & 0.1316 & +0.3427 [0.1796, 0.5224] \\
Ours-Locator-only & 0.3793 & +0.1044 [0.0420, 0.1596] \\
\textbf{Ours} & \textbf{0.4520} & --- \\
\bottomrule
\end{tabularx}
\label{tab:instance}
\end{table}

\begin{figure}[H]
\centering
\includegraphics[width=\textwidth]{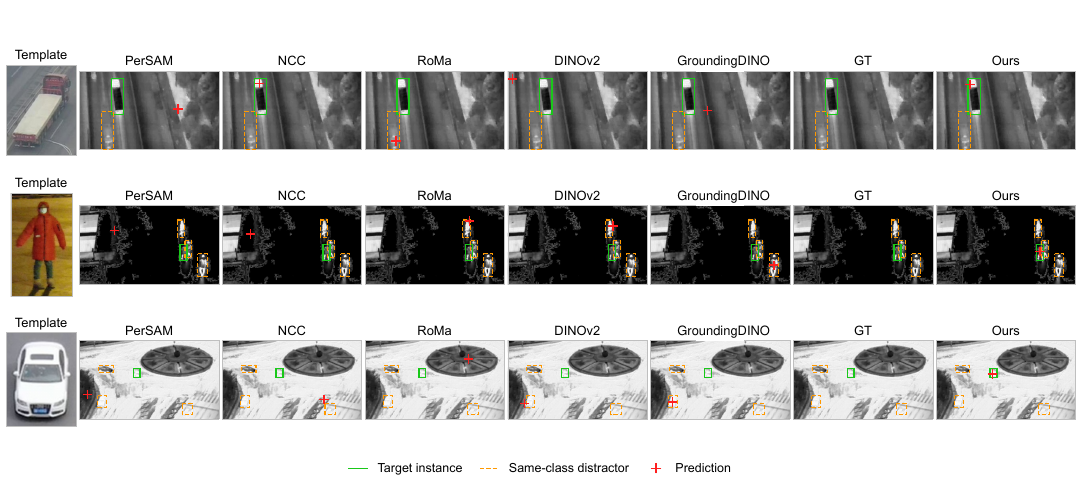}
\caption{Qualitative comparison on hard template--scene pairs: truck\_001 ($t=660$, $f=3990$, $K=1$), pedestrian\_160 ($t=300$, $f=5010$, $K=3$), and car\_103 ($t=6180$, $f=5610$, $K=3$). The first column shows visible templates, and the remaining columns show predicted points on infrared scenes. Green solid boxes denote targets, orange dashed boxes denote same-category distractors, and red crosses denote predictions. Our method hits the target in all three pairs. All five baselines miss the pedestrian and car targets, while NCC and our method hit the truck target.}
\label{fig:qual}
\end{figure}

Figure~\ref{fig:qual} shows three hard examples. For the truck instance, our method and NCC hit the target, while the other four baselines favor background or distractors. For the pedestrian and car instances, all five baselines miss. Our method hits these targets with errors of 7.6 and 17.4 pixels, respectively. These examples illustrate differences in candidate selection under same-category interference.

\subsection{Component Ablations}

The random feature regularizer is attached to the template-side CorrLayer pathway. Without CorrLayer, simple fusion concatenates the two branch features and applies a $1\times1$ projection to preserve visible--infrared connectivity. We therefore compare the valid configurations in Table~\ref{tab:ablation} rather than all $2^3$ combinations.

TCIA improves both front ends substantially. Simple fusion rises from 0.3676 to 0.5391 (+17.2 percentage points), and CorrLayer rises from 0.4131 to 0.5356 (+12.3 percentage points). The two TCIA configurations score 0.5391 and 0.5356. TCIA therefore provides gains with both fusion methods, but this small difference does not rank the fusion methods themselves. The random feature regularizer also shows a consistent trend. Without TCIA, unseen PCK increases from 0.2417 to 0.2761. With TCIA, it increases from 0.3905 to 0.4359 (+4.54 percentage points). These results are consistent with its motivation of reducing overfitting to training instances.

\begin{table}[H]
\caption{System-component ablation.}
\centering\scriptsize\setlength{\tabcolsep}{2.8pt}
\begin{tabular}{lcccccccc}
\toprule
Configuration & CorrLayer & Random reg. & TCIA & Overall & Hard & Seen & Unseen & $\Delta$Overall \\
\midrule
Simple fusion & $\times$ & $\times$ & $\times$ & 0.3676 & 0.3221 & 0.3839 & 0.2419 & -0.1867 \\
CorrLayer only & $\checkmark$ & $\times$ & $\times$ & 0.4131 & 0.3580 & 0.4353 & 0.2417 & -0.1412 \\
Simple fusion + TCIA & $\times$ & $\times$ & $\checkmark$ & 0.5391 & 0.4530 & 0.5521 & 0.4393 & -0.0152 \\
CorrLayer + random reg. & $\checkmark$ & $\checkmark$ & $\times$ & 0.4499 & 0.3823 & 0.4724 & 0.2761 & -0.1044 \\
CorrLayer + TCIA & $\checkmark$ & $\times$ & $\checkmark$ & 0.5356 & 0.4605 & 0.5545 & 0.3905 & -0.0187 \\
Full & $\checkmark$ & $\checkmark$ & $\checkmark$ & 0.5543 & 0.4739 & 0.5697 & 0.4359 & 0.0000 \\
\bottomrule
\end{tabular}
\label{tab:ablation}
\end{table}

\subsection{Task Bottlenecks and Failure Diagnostics}
\label{sec:diagnosis}

We diagnose whether candidate generation is sufficient and where the remaining errors arise using all 327{,}772 pairs. The analysis covers candidate ceilings, temporal separation, instance rank-1, and failure modes. Ours uses three-seed means, while other systems use single models.

\paragraph{Candidate ceiling} We treat the locator's top-$K$ peaks as the candidate set. A pair is a PCK-oracle@$K$ hit if any peak lies within the PCK hit region defined by Equation~\eqref{eq:pck}. Overall PCK-oracle@$K$ increases from 0.4499 at $K=1$ to 0.8513 at $K=20$, a gain of 40.1 percentage points. Values at $K=5$, $K=10$, and $K=20$ are 0.7495, 0.8151, and 0.8513, respectively, with diminishing gains as $K$ increases. On the hard subset, PCK-oracle@20 reaches 0.8240, compared with 0.4773 for Ours. This 34.7-point gap is measured under the same PCK criterion. Under trial-micro aggregation over the same 168{,}387 hard trials, Ours hits 53.0\%--54.8\%. Another 33.8\%--35.7\% contain a PCK-valid top-20 point that is not selected, and 11.35\% contain no PCK-valid top-20 point. Candidate recall therefore covers most target locations, and candidate-level identity selection offers the principal remaining headroom.

\begin{figure}[H]
\centering
\includegraphics[width=\textwidth]{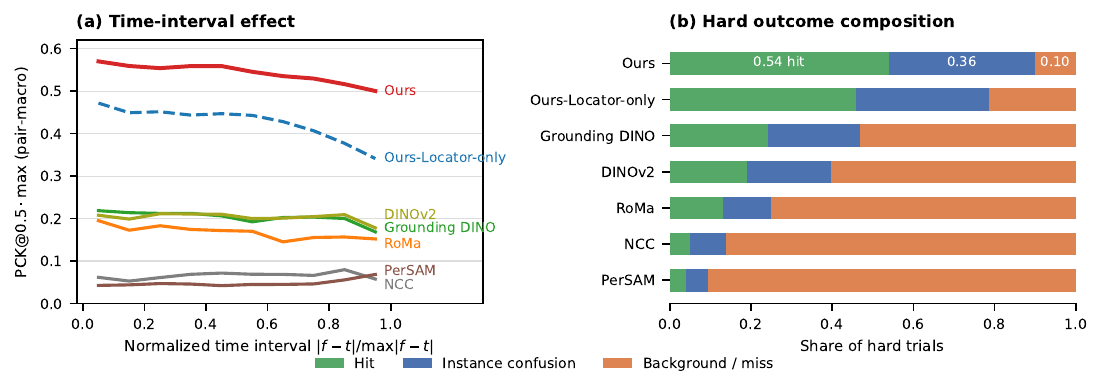}
\caption{Diagnostic results. (a) PCK curves normalized by each instance's maximum temporal separation. Ours uses three-seed means, and the other systems use single models. (b) Trial-micro composition of hits, instance confusion, and background/miss outcomes on the hard subset.}
\label{fig:diag}
\end{figure}

\paragraph{Temporal separation} Figure~\ref{fig:diag}a divides normalized $|f-t|$ into ten bins using each instance's maximum separation. Ours changes from 0.5700 to 0.5003, a decay of 7.0 percentage points. Ours-Locator-only changes from 0.4718 to 0.3412, a decay of 13.1 points. TCIA therefore reduces the short-to-long bin decay by approximately 6.1 points, supporting the role of candidate-level identity supervision in long-term localization.

\paragraph{Instance rank-1 and failure structure} Table~\ref{tab:diag} and Figure~\ref{fig:diag}b report hard-subset diagnostics. Ours reaches an instance rank-1 of 0.5086, exceeding Ours-Locator-only by 7.9 percentage points. Using all hard trials as the denominator, TCIA reduces background misses from 21.3\% to 10.0\% and increases hits from 46.0\% to 53.9\%. Instance confusion simultaneously increases from 32.8\% to 36.1\%. The net gain therefore comes primarily from fewer background misses, while more of the remaining error involves selection among same-category individuals. Hit-state transitions provide a complementary view. Across the three runs, both systems hit 59{,}218--61{,}131 trials, 30{,}056--31{,}169 trials are hit only by Ours, and 16{,}266--18{,}179 are hit only by Ours-Locator-only. Identity adaptation thus yields a consistent net gain in hits while leaving clear headroom in candidate selection.

\begin{table}[H]
\caption{Hard-subset diagnostics. Hard PCK and rank-1 use pair-macro aggregation. Hits, instance confusion, and background/miss outcomes use trial-micro aggregation over all 168{,}387 hard trials. The three outcome columns sum to one up to rounding.}
\centering\footnotesize\setlength{\tabcolsep}{3.5pt}
\begin{tabular}{lccccc}
\toprule
System & Hard PCK & Rank-1 & Hit & Instance confusion & Background/miss \\
\midrule
\textbf{Ours} & 0.4773 & 0.5086 & 0.5394 & 0.3610 & 0.0996 \\
Ours-Locator-only & 0.3823 & 0.4294 & 0.4596 & 0.3276 & 0.2127 \\
Grounding DINO \cite{groundingdino} & 0.1902 & 0.2174 & 0.2431 & 0.2257 & 0.5312 \\
DINOv2 \cite{dinov2} & 0.1783 & 0.1555 & 0.1908 & 0.2072 & 0.6020 \\
RoMa \cite{roma} & 0.1377 & 0.1056 & 0.1316 & 0.1173 & 0.7511 \\
NCC & 0.0437 & 0.0430 & 0.0506 & 0.0875 & 0.8620 \\
PerSAM \cite{persam} & 0.0354 & 0.0291 & 0.0395 & 0.0545 & 0.9060 \\
\bottomrule
\end{tabular}
\label{tab:diag}
\end{table}

\subsection{Extensions}

CSTLoc constructs cross-spatiotemporal pairs from non-contiguous frames within source sequences. 
Its 117 instances and dual-modality interface provide a common basis for extending acquisition conditions 
and template memory. Future multi-source, unregistered, and real cross-voyage dual-modality data, 
together with additional held-out categories and independent instances, can broaden identity verification 
across targets and acquisition conditions.

The current experiments focus on one-to-one VIS$\to$IR localization. 
Future experiments can aggregate templates from multiple historical times and viewpoints into $N$-shot 
instance memory and extend evaluation to VIS$\to$VIS, IR$\to$IR and IR$\to$VIS, directly exploiting the dual-modality 
interface retained by the benchmark. Meanwhile, the 34.7-point gap between hard PCK and hard PCK-oracle@20 
provides a specific target for improving long-term candidate-level identity representations.

\needspace{8\baselineskip}
\section{CONCLUSION}

We studied how frozen vision foundation models can be adapted to cross-modal instance localization and introduced CSTLoc as a benchmark, defining a new task: cross-spatiotemporal visible--infrared instance-level object localization. The two-stage method separates high-recall proposal generation from category-free identity verification. TCIA makes template identity an optimizable candidate-discrimination signal during training rather than relying on one-off generic similarity at inference.

Across 327{,}772 test pairs, the complete method achieves a three-seed mean pair-macro PCK@$0.5\cdot\max$ of 0.5543, an instance-macro PCK of 0.4520, and a PCK-oracle@20 of 0.8513. Component ablations, instance-level intervals, and hit-state transitions characterize the gains from TCIA. Temporal and failure diagnostics further show that TCIA reduces performance decay and background misses. The resulting decomposition of proposal recall and identity selection provides a focused route for adapting foundation models to cross-modal instance search and a basis for future cross-source acquisition and multi-template memory.

\section*{Supplementary Materials}
The data splits and exclusions are summarized in Table S1.

\setcounter{table}{0}
\renewcommand{\thetable}{S\arabic{table}}
\begin{table}[H]
\caption{Data splits and exclusions. Valid directories exclude the six instances whose visible templates are unusable.}
\centering\footnotesize\setlength{\tabcolsep}{4pt}
\begin{tabularx}{\linewidth}{@{}lcccX@{}}
\toprule
Split & Directories & Valid directories & Valid pairs & Excluded instances \\
\midrule
train & 70 & 67 & 614{,}221 & \path{pedestrian_205/208/216} \\
val & 23 & 20 & 171{,}587 & \path{animal_004/pedestrian_204/pedestrian_207} \\
test & 24 & 24 & 327{,}772 & None \\
\midrule
Total & 117 & 111 & 1{,}113{,}580 & 6 instances \\
\bottomrule
\end{tabularx}
\label{tab:supp_splits}
\end{table}

\section*{Acknowledgments}

The authors used Kimi-k3.1pro and deepseek-4.1flash to assist with code debugging, repository management and language polishing. All AI-assisted outputs were reviewed and verified by the authors, who take full responsibility for the work.

\subsection*{Funding}
This work was supported by Innovation Research Foundation of National University of Defense Technology.

\subsection*{Author Contributions}
B.H. and C.Y. conceived the idea. C.Y. developed the methodology and curated the data, including dataset construction. 
H.F. and B.H. provided resources and conducted the formal analysis.  
B.H. and C.Y. collaboratively wrote and revised the manuscript. 
H.F. provided valuable advice on the writing and revision of the paper.
All authors read and approved the final manuscript.

\subsection*{Competing Interests}
The authors declare that they have no competing interests.

\subsection*{Data Availability}
The CSTLoc dataset will be made publicly available on GitHub upon acceptance of this article. Before public release, academic access requests may be sent to Chang Yao at \href{mailto:yaochang_@nudt.edu.cn}{yaochang\_@nudt.edu.cn}. The release will include licensing terms and will comply with the licensing and redistribution conditions of the source DUT-VTUAV dataset.

\bibliographystyle{unsrtnat}
\bibliography{refs_ic2}

\end{document}